\documentclass{article}
\usepackage[preprint]{colm2025_conference}
\setcitestyle{numbers,square,comma}
\usepackage[margin=1.25in]{geometry}
\usepackage{graphicx}
\usepackage{amsmath}
\usepackage{booktabs}
\usepackage{tabularx}
\usepackage{flafter}
\usepackage{microtype}
\usepackage{xspace}
\usepackage{marvosym}
\usepackage{hyperref}
\hypersetup{
  colorlinks=true,
  linkcolor=blue!45!black,
  citecolor=green!35!black,
  urlcolor=blue!55!black
}

\newcommand{\cofirst}{\textsuperscript{*}}
\newcommand{\plead}{\textsuperscript{\textdagger\Letter}}

\newcommand{\pairouter}{\textsc{PAI-Router}\xspace}

\title{PAI-Router: A MaaS Platform for Universal Physical AI}
\author{Physical Intelligence Team, Shanghai AI Laboratory}

\begin{document}
\maketitle

\begin{abstract}
Recent advances in robot learning are enabling providers to offer robotic capabilities through APIs.
As these services become available, using them in robot applications requires a connection between provider interfaces and the robot's observations, actions, and execution loop.
We present \pairouter, to our knowledge the first provider-agnostic Model-as-a-Service routing platform that connects third-party physical AI APIs and self-hosted backends to robot execution through a unified interface.
By describing each service's capabilities and robot configuration, the platform brings service selection, backend routing, and action delivery into a common workflow.
We examine latency and concurrent serving in simulation, evaluate model services on a common benchmark, and demonstrate their use on real robots.
Together, these studies illustrate how the platform supports service evaluation and task execution across providers and robot embodiments, while backend replication expands capacity for concurrent sessions.
The platform is available at \url{https://pai-router.shlab.org.cn/}.

\end{abstract}

\section{Introduction}
\label{sec:introduction}

Physical AI brings perception, modeling, decision-making, and action into a continuous loop with the physical world, where behavior must respond to feedback and real-world constraints~\citep{zhang2026physicalai}.
Within this broader field, robots provide a direct setting in which learned capabilities become physical behavior.
Recent advances in robot learning are making these capabilities more reusable across tasks and embodiments.
OpenVLA~\citep{kim2024openvla}, $\pi_0$~\citep{black2024pi0}, and GR00T N1~\citep{nvidia2025grootn1} provide pretrained policies that can be adapted to particular robots and applications.
As these capabilities improve, providers are also changing how developers obtain and use them.
Physical Intelligence's Pi API~\citep{physicalintelligence2026api} offers hosted model adaptation and inference, while Gemini Robotics ER 2~\citep{google2026geminiroboticser2} makes high-level embodied reasoning available through the Gemini API.
These offerings allow applications to draw on services that providers maintain and update, alongside models deployed by developers themselves.

However, turning service access into robot behavior still requires substantial integration.
An application must connect each service's inputs and outputs to the robot's cameras, state representation, action space, and execution rate.
For language-model applications, OpenRouter~\citep{openrouter2026} illustrates how a common API can simplify access to multiple models and providers, including switching models and routing requests among providers.
A comparable platform for physical AI must carry this connection through to execution, so that a selected service receives suitable observations and its responses reach the robot in the expected form and at the appropriate time.

We therefore present \pairouter, a provider-agnostic Model-as-a-Service (MaaS) routing platform connecting physical AI services to robot applications.
An application selects a service from the platform catalog, and a robot client sends observations through a common protocol.
Using explicit model and embodiment descriptions, the gateway checks compatibility, adapts the exchange, and routes the session to a suitable backend.
Returned actions then pass to the client for execution according to the service's control configuration, while session records connect the selected model revision to its use on the robot.
This workflow accommodates self-hosted inference, external APIs, and custom services, with the backend described by the capability and interface it exposes.
Moreover, the platform supports task orchestration, which decomposes long horizon tasks into shorter subtasks and dispatches them to the appropriate models.
Execution feedback then helps refine task orchestration.

To examine this workflow in use, we combine controlled simulations, benchmark evaluation, and real-robot demonstrations.
The simulations characterize how inference delay affects task execution and how the serving path responds to concurrent load, informing choices about action delivery and deployment capacity.
In the concurrent serving test, adding a second backend replica yields $1.95\times$ the throughput and 48\% lower p95 response latency at 32 sessions, illustrating how additional backend capacity supports growing demand.
Alongside these system tests, zero-shot evaluation on EBench~\cite{gao2026ebench} compares model services under a common task protocol, with their differing patterns of partial progress identifying scenarios for further adaptation.
Real-robot demonstrations then exercise the service path across embodiments, including a three-stage task completed through a provider handoff on the same robot.
Together, these studies show how the platform connects service evaluation, capacity management, and physical execution in robot applications.

The execution records gathered along this service path also provide a basis for examining how physical AI services are measured.
Language-model token counts describe processed or generated content, whereas the use of a robot service also depends on when its actions are executed and what they help accomplish.
This motivates the idea of a physical AI token as a conceptual link between service consumption, physical execution, and task outcomes, informing future evaluation and pricing.

Our contributions are summarized as follows.
\begin{itemize}
  \item We design a shared service architecture that connects heterogeneous physical AI backends to robots through explicit observation, action, and embodiment contracts.
  This allows providers to expose their capabilities through reusable interfaces and application developers to select services without rebuilding the complete robot integration for each backend.
  \item We implement backend routing and robot-side action delivery within an operational platform, linking service selection and model revisions to execution records.
  These records make service behavior traceable across deployments and provide a common basis for evaluating and refining model-selection strategies.
  \item We evaluate the serving platform through controlled simulations and real-robot applications, connecting its timing and scaling behavior to task execution across heterogeneous services and embodiments.
  The studies provide a common basis for assessing service capacity and deployment choices, alongside demonstrations of the complete model--platform--robot path.
\end{itemize}

\section{Background}
\label{sec:background}

\subsection{From Robot Models to API Services}

Robot foundation models give providers a reusable starting point for supporting different applications.
OpenVLA~\citep{kim2024openvla} combines pretrained vision and language representations with robot demonstrations, while $\pi_0$~\citep{black2024pi0} uses flow matching and GR00T N1~\citep{nvidia2025grootn1} uses a diffusion transformer for continuous action generation.
Building on these models, providers can package inference and adaptation as services, with robot configuration specifying how outputs enter the execution loop.

\begin{table}[t]
  \centering
  \small
  \setlength{\tabcolsep}{4pt}
  \renewcommand{\arraystretch}{1.15}
  \begin{tabularx}{\linewidth}{@{}>{\raggedright\arraybackslash}p{0.15\linewidth}>{\raggedright\arraybackslash}p{0.21\linewidth}>{\raggedright\arraybackslash}X >{\raggedright\arraybackslash}X@{}}
    \toprule
    Example & Delivery & Returned capability & Robot integration \\
    \midrule
    Pi API~\citep{physicalintelligence2026api} & Hosted adaptation and inference & Actions from an adapted policy & Application data and robot configuration \\
    Dream API~\citep{dreamlabs2026dream1} & Hosted policy API & Dream-1 manipulation action chunks & Supported bimanual robot configuration \\
    RoboAPI~\citep{poke2026roboapi} & Hosted policy API and local runtime & Poke-Aurora end-effector action chunks & Wrist camera, pose control, and calibration \\
    WALL-API-1.0~\citep{xsquare2026wallapi} & Hosted policy API & End-effector and gripper trajectories & Declared embodiment, camera, and frame conventions \\
    Gemini Robotics ER 2~\citep{google2026geminiroboticser2} & Hosted reasoning API & Plans and tool calls & Application-supplied control tools \\
    OpenPI~\citep{openpi2026} & Self-hosted code and policy server & Action chunks over WebSocket & Checkpoint-specific observation and action transforms \\
    \bottomrule
  \end{tabularx}
  \caption{Representative ways to deliver physical AI capabilities.
  The services expose different capabilities and robot integration requirements.}
  \label{tab:service-landscape}
\end{table}

Table~\ref{tab:service-landscape} summarizes representative delivery modes.
Pi API~\citep{physicalintelligence2026api} manages fine-tuning and hosted inference, allowing developers to upload data and invoke an adapted model through a gateway.
Dream API~\citep{dreamlabs2026dream1} exposes Dream-1 as a hosted manipulation policy for supported bimanual robots, while Poke's RoboAPI~\citep{poke2026roboapi} serves Poke-Aurora using camera observations, robot state, and instructions to generate action chunks.
X Square Robot's WALL-API-1.0~\citep{xsquare2026wallapi} (Wall-X API) provides hosted action generation through an interface that declares embodiment-specific observation and end-effector action conventions.
These services make remote action generation accessible through different robot setup and invocation paths.
Other delivery modes broaden the scope of this ecosystem.
Gemini Robotics ER 2~\citep{google2026geminiroboticser2} provides high-level embodied reasoning and task orchestration, calling lower-level control tools for motor execution.
OpenPI~\citep{openpi2026} instead supplies code and checkpoints for developer-managed deployment, including a WebSocket policy server that can run separately from the robot.
A shared platform can organize these capabilities through their service interfaces while allowing providers to choose the models and software behind them.

For the action-generating services described above, separating inference from the robot is practical when local control can continue between remote responses.
Action Chunking with Transformers (ACT)~\citep{zhao2023act} predicts a sequence of actions from an observation, allowing several commands to be executed between inference responses.
Remote policy serving can use this interval to compute the next response while the client maintains the local execution loop.
Its usefulness depends on network and inference delays, the remaining executable actions, and the rate at which the scene changes.
Action delivery and execution timing therefore become part of the service integration problem.

\subsection{Adjacent Systems for Serving and Robotics}
\label{sec:related-systems}

\pairouter sits at the intersection of several established infrastructures, each covering a different part of the service path.
Cloud robotics moves computation and coordination off the robot~\citep{kehoe2015cloudrobotics}, and middleware such as ROS~2 transports messages between processes behind a common tooling layer~\citep{macenski2022ros2}.
On the serving side, systems such as vLLM~\citep{kwon2023vllm} and Triton~\citep{triton2026server} manage batching, memory, and replicas behind a provider endpoint.
These infrastructures provide communication and inference support, while a robot application still needs to connect provider inputs and outputs to observation meaning, action interpretation, and control timing.

For text models, unified access is further along.
LiteLLM~\citep{litellm2026proxy} maps many provider APIs onto one interface, OpenRouter~\citep{openrouter2026} routes requests across providers, and RouteLLM~\citep{ong2025routellm} and FrugalGPT~\citep{chen2024frugalgpt} select models to balance cost and quality.
The unit of exchange, however, is the token.
Such routing carries no embodiment constraints, action semantics, or timing obligations for physical control.

Robot-facing serving is younger.
OpenPI~\citep{openpi2026} serves its own checkpoints over WebSocket, LeRobot~\citep{cadene2026lerobot} packages policy inference with open model releases, and RoboOS~\citep{tan2025roboos} coordinates embodied agents through a hierarchical controller.
Each binds serving to one model family or one orchestration stack, and none routes among independent providers through a shared contract that extends to the robot.
Bringing independent providers into a common service path therefore requires a shared layer that relates model choice to robot compatibility and action delivery.

\subsection{Why a Shared Routing Platform Is Currently Needed}

OpenRouter~\citep{openrouter2026} illustrates the model choice and operational visibility that a shared routing layer can provide.
Through a common API and model catalog, developers can choose among models from different providers and switch models while retaining the surrounding application code.
When a model is available from several providers, routing can prioritize price, latency, or throughput and fall back to another provider when an endpoint fails~\citep{openrouter2026routing}.
This gives applications room to adjust service choices as their requirements and the available models change.
A common entry point also makes service use visible across models.
OpenRouter reports token consumption and cost for requests, while its public rankings aggregate the volume of tokens processed by each model~\citep{openrouter2026usage,openrouter2026rankings}.
These records reveal adoption and demand, giving developers a view of practical usage alongside benchmark results and model descriptions.
Together, model choice, operational flexibility, and comparable usage records support both application development and deployment.

These benefits become increasingly relevant as physical AI services expand.
The APIs in Table~\ref{tab:service-landscape} organize access around their own invocation and robot setup paths, so comparing or switching services involves reconciling endpoints with camera layouts, state representations, action spaces, and control configurations.
Even two services that accept images and return numeric arrays can assign different meanings to joint order, coordinate frames, units, or action timestamps.
A shared platform can make compatible services discoverable and selectable through one workflow, while explicit observation and action contracts carry the selected service's requirements through to the robot.
The same service path can then collect usage, latency, and task records across backends, giving researchers and application developers a common basis for comparison.

This connection must continue after a request is routed.
Returned actions enter a loop in which commands are consumed over time and new observations reflect their effects.
The client therefore coordinates inference requests with action consumption according to the selected service's timing configuration.
Meanwhile, session records associate the chosen backend and model revision with the resulting execution.
These requirements motivate \pairouter's design around unified service access, routing informed by service contracts, and coordinated action delivery.

\section{The \pairouter Platform}
\label{sec:platform}

\pairouter addresses the integration, selection, and timing requirements in Section~\ref{sec:background} by carrying shared service descriptions through the model--platform--robot path.
Contracts make observation and action conventions explicit, allowing adapters to reconcile heterogeneous interfaces.
The router uses these descriptions to select compatible services and assign a backend, while the robot client coordinates returned action chunks with local execution.
These responsibilities are organized into contract, orchestration, and execution layers.

\begin{figure}[htbp]
  \centering
  \includegraphics[width=0.99\linewidth]{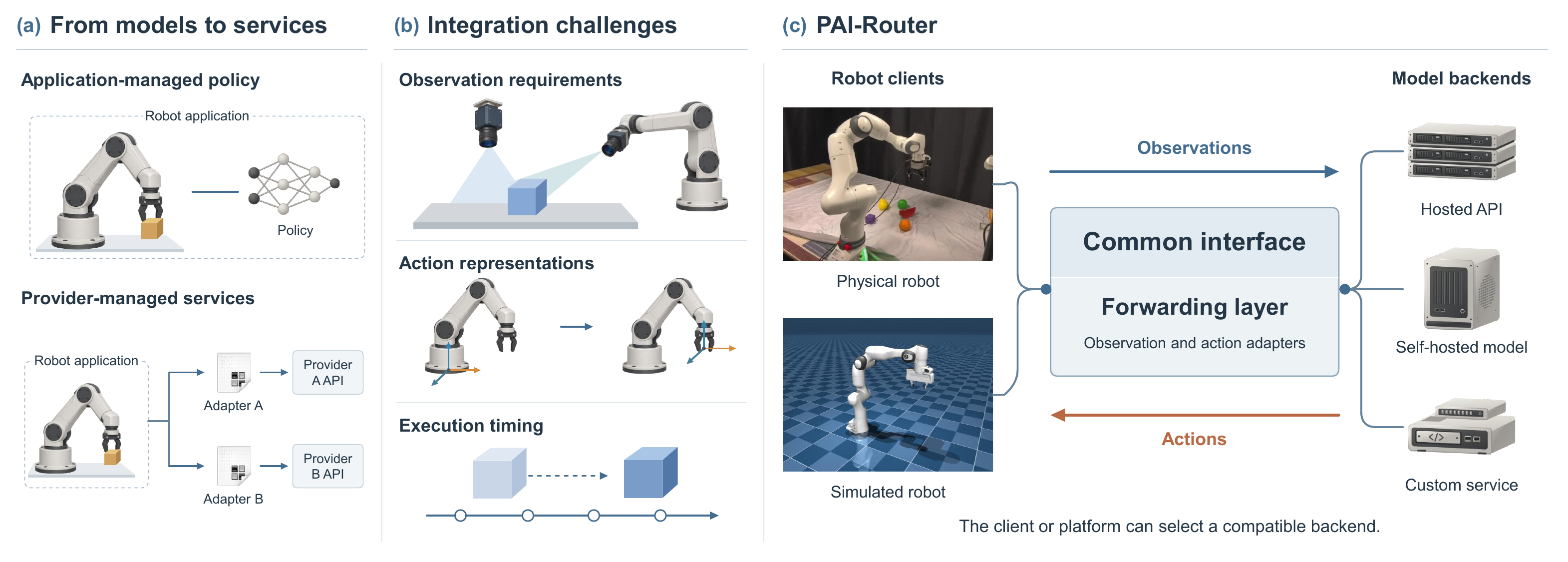}
  \caption{From model access to robot execution with \pairouter.
  (a) Moving from application-managed policies to provider-managed services introduces separate API integrations.
  (b) Integration must reconcile observation requirements, action representations, and execution timing.
  (c) A common interface and forwarding layer with observation and action adapters connect physical and simulated robot clients to hosted APIs, self-hosted models, and custom services.
  The client or platform selects a compatible backend that receives robot observations and returns actions.}
  \label{fig:platform-architecture}
\end{figure}

Keeping these responsibilities separate allows service integrations, task planning, and local control to evolve through the same declared interface.
For example, a new service supplies its contract and interface mapping, allowing existing routing logic and robot clients to use it through the shared vocabulary.
Figure~\ref{fig:platform-architecture} places this design in the transition from application-managed policies to provider-managed services, highlighting the observation, action, and timing requirements that arise at the robot boundary.
Its common interface and forwarding layer connect physical and simulated clients to hosted APIs, self-hosted models, and custom services, with compatible backend selection by the client or platform.
Here, a service is a catalog entry exposing a model or another capability, a provider supplies it, and a backend is the concrete serving endpoint.
The control plane manages these service descriptions alongside task plans, access, and deployments.
Each execution session applies the agreed mappings and binds the selected service to a backend and served revision, identifying the deployment that produced its actions.
Execution records then link these decisions to latency, delivered actions, and task outcomes, informing later service assignments.

\subsection{Unified Model Services and Robot Interfaces}
\label{sec:interfaces}

Using a service on a robot requires agreement about the meaning of its inputs and outputs, including camera roles, state layout, action spaces, units, and reference frames.
Even arrays with the same shape can describe different physical quantities, so \pairouter gives self-hosted, provider-managed, and custom services a common way to declare these conventions.
Each service and robot publishes a contract, and an agreed pairing establishes a session that binds them for a sequence of observations and actions.

\paragraph{Service Contracts.}
A model service describes its capabilities and requirements in the five blocks shown in Table~\ref{tab:contract-blocks}.
Capability identifies its role, skills, and supported embodiments, while Observation specifies camera inputs, history, state fields, sensors, and instructions.
Action describes the space and interpretation of its outputs, including absolute or delta semantics, frames, rotations, units, and gripper ranges.
Timing adds the action horizon and control rate, and Operations records latency, cost, concurrency, and the served revision.

Because the contract makes requirements and output types explicit, the same vocabulary can also describe other service roles, such as world models returning video, latents, or value estimates and planners returning structured decisions.
This gives the router a common description of the capabilities available behind different service interfaces.

\begin{table}[tbp]
  \centering
  \small
  \setlength{\tabcolsep}{4pt}
  \renewcommand{\arraystretch}{1.25}
  \begin{tabularx}{\linewidth}{@{}>{\raggedright\arraybackslash}p{0.13\linewidth}>{\raggedright\arraybackslash}X>{\raggedright\arraybackslash}X@{}}
    \toprule
    Block & Service declares & Robot declares \\
    \midrule
    Capability & Role, skills, and supported embodiments & Embodiment, degrees of freedom, and control modes \\
    Observation & Camera roles, resolution, history, state fields, sensors, and instruction & Available cameras, state fields, and sensor channels \\
    Action & Space, per-field mode, frame, units, and gripper range & Executable spaces, joint limits, and action fields \\
    Timing & Action horizon and control rate & Control clock and execution window \\
    Operations & Latency, cost, concurrency, and served revision & Session limits and safety envelope \\
    \bottomrule
  \end{tabularx}
  \caption{The shared contract vocabulary.
  A session is admissible when the service's requirements are contained in the robot's declarations.}
  \label{tab:contract-blocks}
\end{table}

\paragraph{Robot Vocabulary and Adaptation.}
On the robot side, the shared vocabulary describes the embodiment, degrees of freedom, available cameras and sensors, state fields, executable action spaces, and control rate.
Custom camera roles and sensor channels can be declared alongside optional fields for multi-finger grippers, mobile bases, and additional actions.
Protocol versions are checked at session setup, and additive extensions allow older robots and newer services to exchange the fields they share.
For action-generating services, this shared boundary uses physical quantities, named camera roles, absolute joint or end-effector targets, SI units for pose, and a normalized gripper opening.
Model-native keys, tensor layouts, and normalization statistics remain within the service integration, which maps them to the shared vocabulary.
When a model predicts deltas, the adapter recovers absolute targets using the contract's declared reference, either the source observation or the preceding action target, together with the specified translation frame and rotation composition.

Because services and robots each implement this shared boundary, integration work can be organized around the two sides individually.
Each new service maps its native interface to the shared vocabulary once, and each new robot implements that vocabulary once, giving $N + M$ integrations for $N$ services and $M$ robots in place of $N \times M$ separate pairings.
The mapping covers camera selection and resizing, state assembly, absolute and delta conversion, frame and rotation composition, and gripper scaling.
Where a mapping depends on robot geometry, the integration also supplies the relevant calibration, such as the transform to a common base frame.

\begin{figure}[htbp]
  \centering
  \includegraphics[width=\linewidth]{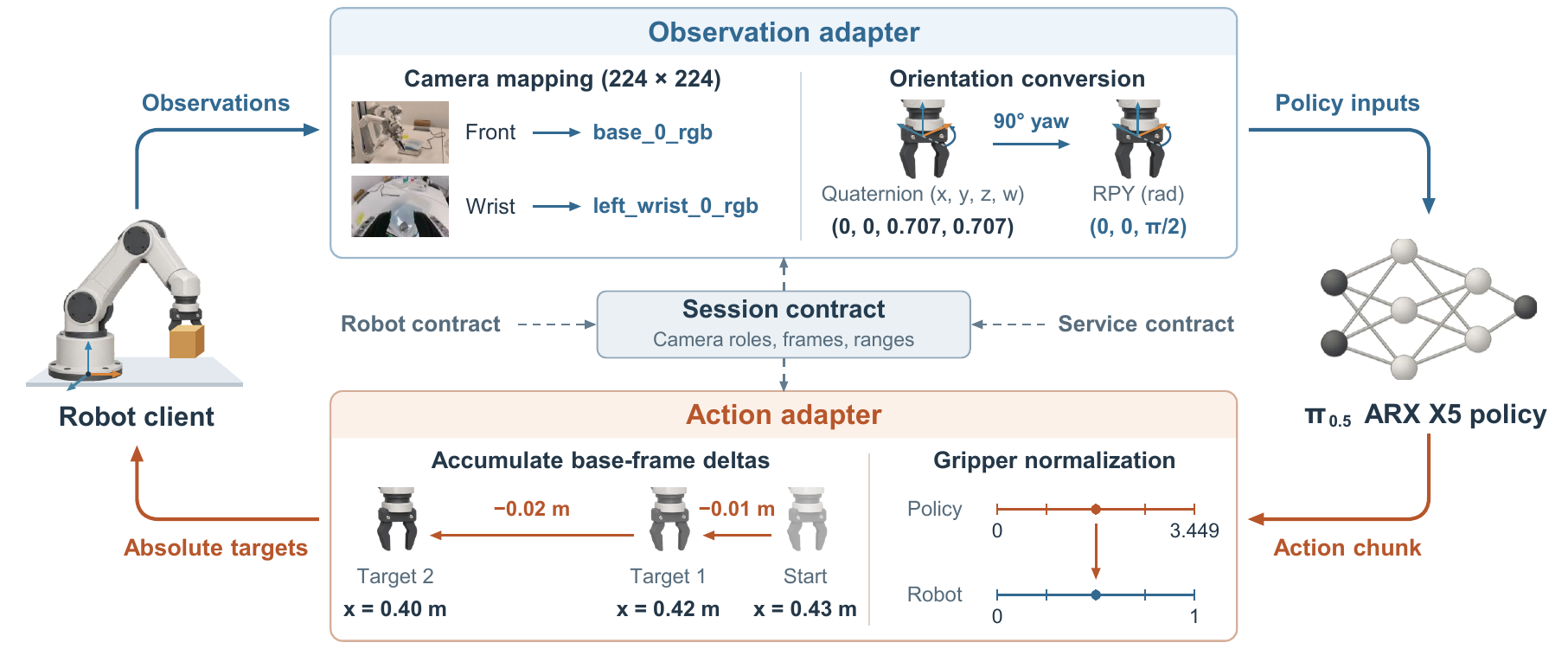}
  \caption{Contract-driven adaptation illustrated with the $\pi_{0.5}$ ARX X5 service.
  Robot and service declarations establish the session contract, which configures both adapters.
  Solid blue and orange arrows show observation and action flow, while dashed arrows indicate configuration.
  The camera views and numeric examples illustrate the corresponding mappings and conversions.}
  \label{fig:interface-adaptation}
\end{figure}

Figure~\ref{fig:interface-adaptation} shows how the session contract configures observation and action adaptation for the $\pi_{0.5}$ ARX X5 service used in Section~\ref{sec:concurrent-serving}.
On the observation path, the adapter maps front and wrist views to the policy's input keys and resizes them to $224\times224$.
It also converts orientation from $(x,y,z,w)$ quaternions to roll--pitch--yaw (RPY) angles in radians, with the illustrated $90^\circ$ yaw representing the same physical orientation in both forms.
On the return path, successive translation deltas in the base frame are accumulated into absolute targets, while gripper commands are rescaled from the policy's $[0,3.449]$ range to the robot's normalized $[0,1]$ range.

\paragraph{Session Admission.}
At session setup, the gateway checks the service's requirements against the robot's declarations.
Let $R(s)$ be the observations required by service $s$, $C(r)$ the channels reported by robot $r$, $a(s)$ the service's action space, and $A(r)$ the spaces the robot can execute.
A session is admissible when $R(s) \subseteq C(r)$ and $a(s) \in A(r)$, with embodiment support checked at the same time.
If a requirement is unmet, the platform rejects the session before producing actions and reports the missing fields.
The same compatibility predicate supplies routing with a uniform candidate set, so interface agreement guides service selection as well as admission.
Because the service accesses the robot through this boundary and the robot receives actions through the agreed vocabulary, robot drivers and model-specific representations remain local to their respective implementations.

\subsection{Model Routing and Task Orchestration}
\label{sec:routing}

Once the contract checks establish which services can run on a robot, routing determines which service will perform the work and which backend will serve the resulting session.
Applications can select a service directly from the catalog or use task orchestration to assign services to the steps of a longer workflow.
For an orchestrated workflow, each subtask specifies a goal, required skills, observation and action requirements, dependencies, and a success criterion, giving the router a common unit for service assignment.
In both cases, the selected service is bound to an execution session whose backend is chosen by the platform.

As Table~\ref{tab:routing-levels} shows, routing first selects a service for the subtask and then selects a backend and revision for the serving session.
The first decision draws on task semantics, interface requirements, load, cost, and model memory derived from earlier execution outcomes, and remains stable within the subtask.
For a new session, the gateway considers the selected service's current revision, filters replicas by capacity, and prioritizes backend health before choosing the replica with the fewest active sessions.
The session remains bound to that backend and revision, so subsequent requests follow a consistent serving path while new sessions can use other replicas.
Applications can thus retain their task-level assignments as the serving infrastructure changes.

\begin{table}[htbp]
  \centering
  \small
  \setlength{\tabcolsep}{4pt}
  \renewcommand{\arraystretch}{1.25}
  \begin{tabularx}{\linewidth}{@{}>{\raggedright\arraybackslash}p{0.19\linewidth}>{\raggedright\arraybackslash}p{0.11\linewidth}>{\raggedright\arraybackslash}X>{\raggedright\arraybackslash}p{0.18\linewidth}@{}}
    \toprule
    Decision & Scope & Inputs & Changes when \\
    \midrule
    Service assignment & Subtask & Skills, contract fit, model memory, load, and cost & Plan is revised \\
    Backend selection & Session & Health, capacity, and served revision & Session switches \\
    \bottomrule
  \end{tabularx}
  \caption{Two levels of routing.
  Service assignment is semantic and stable within a subtask.
  Backend selection is operational and can change per session.}
  \label{tab:routing-levels}
\end{table}

\paragraph{Service Assignment.}
When the platform assigns a service to a subtask, it begins by checking tenant access, embodiment compatibility, observation and action coverage, availability, and capacity.
These checks extend the interface compatibility established in Section~\ref{sec:interfaces} to the current serving conditions.
For a subtask $q$ and robot $r$, the router first considers eligible services whose declared skills overlap with the requested skills; if none match, it considers all eligible services.
Let $\mathcal{C}(q,r)$ denote the resulting candidate set.
The router then selects a service according to
\begin{equation}
  s^\star = \underset{s \in \mathcal{C}(q,r)}{\arg\max}
  \left[\mathbf{w}^{\mathsf T}\boldsymbol{\phi}(s,q,r) + b(s,q,r)\right],
  \label{eq:service-selection}
\end{equation}
where $\boldsymbol{\phi}(s,q,r)$ collects dimensionless scores for skill match, historical success, load, latency, cost, and revision information, with larger values favoring selection.
The configurable weights $\mathbf{w}$ determine the relative importance of these factors, while $b(s,q,r)$ combines an exploration bonus for services with few recorded attempts and a preference for a service named in the subtask's model hint.
Historical success is estimated from earlier outcomes for the service revision, embodiment, and skill, using the model memory updated after each subtask.
Scoring only services in $\mathcal{C}(q,r)$ keeps these preferences within the interface and operational constraints, while the weights allow deployments to adjust their priorities.
The router also retains the scores and selection rationale alongside the reasons for rejecting ineligible services, making each assignment traceable to its inputs.

\paragraph{Task Orchestration and Feedback.}
For task-level workflows, the planner supplies the subtasks on which these assignments operate.
It receives the task instruction, a robot snapshot, and the service catalog, from which it produces a structured plan using the shared vocabulary.
Before execution, the platform checks that dependencies reference known subtasks and form a directed acyclic graph.
The resulting plan specifies goals, skills, interface requirements, and success criteria while leaving motor commands to robot execution, making the plan checkable, replayable, and comparable across models.
By expressing intermediate goals and skills explicitly, this hierarchy lets service assignment match each stage to a suitable policy using experience from earlier runs.
If planning fails or returns an invalid plan, the platform falls back to a single-subtask plan.

Once the plan is validated and its services assigned, the client executes the next ready subtask and reports its result through the task API.
The executing application supplies the success judgement through its completion logic or operator confirmation, together with the execution duration and an optional final scene snapshot.
A successful result advances the workflow to the next ready step, while a failure updates model memory and can trigger replanning and fresh service assignments within the configured retry budget.
A change of service opens a new session and negotiates its contract for the same robot, after which the client sends the new goal and a fresh observation of the scene left by the preceding step.
Steps assigned to the same service can reuse a session.
Each plan revision retains earlier assignments and outcomes, so the evidence accumulated during execution remains available as the task progresses.

After each subtask, the platform records its outcome and duration under the tenant, service, served revision, embodiment, and skill.
These keys distinguish the conditions in which a service was used, since the same model can behave differently across robots and skills, and an updated revision can change behavior under an unchanged service name.
These records form the model memory from which the router estimates success using a recency-weighted posterior.
The estimate supplies the historical-success term in Equation~\ref{eq:service-selection}, connecting execution outcomes to subsequent service assignments.
Tenant isolation keeps each organization's experience within its own decisions, while revision-level records allow the router to associate a particular deployment with its performance on an embodiment and skill.

\subsection{Action Delivery and Service Operations}
\label{sec:delivery}

Once a service and backend have been assigned, their outputs need to enter a robot control loop that advances between inference responses.
Action chunking~\citep{zhao2023act} bridges these time scales by generating future targets at a few hertz for a local controller that consumes targets at tens of hertz.
\pairouter coordinates the two rates through robot-side scheduling, keeping the execution clock, action buffer, and safety envelope close to the hardware.
Clients can overlap inference with buffered execution or alternate inference with a fixed execution window.
Both modes use the same action contract, with different schedules for requesting and consuming chunks.

As chunks enter the local action buffer, each is bound to its source observation, and its targets are indexed by absolute control ticks rather than by offsets from response arrival.
When a response arrives late, targets whose ticks have passed are discarded and the remaining targets fill future ticks.
The execution invariant is that a target runs only at the tick for which it was predicted.
Late responses therefore reduce coverage, while the shared tick axis gives the client a consistent way to splice successive chunks.
Because targets are interpreted through the action contract, this scheduling process remains independent of model-specific action semantics.

\paragraph{Latency Budget and Prefetch.}
The nominal prediction span is $H/f$ seconds for a chunk of $H$ targets at $f$ hertz.
For buffered execution, refill timing depends on the executable actions remaining when the next request is issued and on the portion of the returned chunk that still covers future execution.
The response should arrive before the current buffer is exhausted and extend coverage through the next refill.
This timing requirement is assessed using the client-observed round-trip time (RTT), which includes communication, queueing, inference, and response processing, with headroom for variation.

Within this buffered mode, the client can request the next chunk before the current buffer empties, giving the service more time when the latency budget is tight.
More frequent requests increase serving load and can replace pending targets, creating a trade-off between earlier refill and resource use.
With one request in flight, $H/\mathrm{RTT}$ is an upper bound on the rate of returned targets before elapsed or superseded rows are removed.
Additional in-flight requests can increase this return rate when backend capacity permits, while usable action coverage also depends on chunk overlap.

Applications can also select synchronous execution, which alternates action generation with execution.
The client dispatches a fixed window of actions, refreshes the observation, and waits for the next response, giving each cycle an explicit observation point and a predictable pause.
Across these execution modes, the prefetch threshold, number of in-flight requests, execution window, and observation refresh can be configured to suit task requirements and measured round-trip time.
If the execution queue empties, the client records an underrun and reports a timing failure.

\paragraph{Service Operation and Reporting.}
These delivery choices govern individual sessions, while service operation keeps the shared infrastructure available as session demand and model revisions change.
Access control, quotas, and admission limits determine who can use each service and the capacity a session may consume.
Health and readiness monitoring then govern which deployments accept new sessions, while draining supports revision changes.
New sessions use the updated deployment, and existing sessions finish on the revision with which they started.

To relate serving conditions to execution, the platform links records from the gateway, client, and task workflow.
Serving records identify the route, revision, and service latency; delivery records capture round-trip time, discarded targets, and underruns; and task records describe subtask outcomes.
Together, they help distinguish a capable model affected by poor serving, a fast service whose actions arrive too late, and an episode that fails despite timely delivery because the model selected an unsuitable action.
By relating these observations to the robot, skill, and served revision, execution records support evaluation and update the model memory used in later assignments.

\section{Evaluation and Demonstrations}
\label{sec:evaluation}

We evaluate how the service path developed in Section~\ref{sec:platform} behaves under time-sensitive execution, concurrent demand, and heterogeneous deployments.
A controlled simulation first examines how inference delay affects a moving-target task, after which a replay workload measures throughput and response latency as the number of sessions and backend replicas increases.
An EBench tabletop evaluation and real-robot demonstrations then examine task execution across model services, followed by a cross-provider handoff on one robot.
The studies address three research questions.
\begin{itemize}
  \item \textbf{RQ1.} How does inference delay affect task success when the scene continues to change during synchronous execution?
  \item \textbf{RQ2.} How do throughput and tail latency change with concurrent sessions, and how effectively does adding a backend replica scale the service?
  \item \textbf{RQ3.} How does a unified serving platform support physical task execution across heterogeneous model services and robot embodiments?
\end{itemize}
Sections~\ref{sec:simulation}, \ref{sec:concurrent-serving}, and~\ref{sec:demonstrations} address RQ1, RQ2, and RQ3, respectively.

\subsection{Inference Latency and Task Success in Simulation}
\label{sec:simulation}

We reproduce the moving-target set-down scenario from VLALagBench~\citep{wen2026vlalagbench}.
In this scenario, the robot must place a bowl on a plate that travels along a closed path at a nominal speed of $0.1\,\mathrm{m/s}$.
We use the released $\pi_{0.5}$ LIBERO checkpoint, which returns 10 action steps per inference call.
Execution is synchronous at 20\,Hz, with 50\,ms per control step.
While the robot waits for the next prediction, however, the target continues to move.
To measure the effect of added delay, we vary the configured inference delay from 0 to 350\,ms in 50\,ms increments, corresponding to zero to seven control periods.
The 0\,ms setting serves as the baseline with no configured delay.
For a consistent comparison, we reuse the same set of trial IDs at each setting and measure success as the fraction of episodes that complete the task.
Each setting contains 100 episodes, for a total of 800.
Each setting uses a dedicated RTX 4090, four simulation workers, and batches of at most four.

\begin{figure}[!htb]
  \centering
  \includegraphics[width=0.74\linewidth]{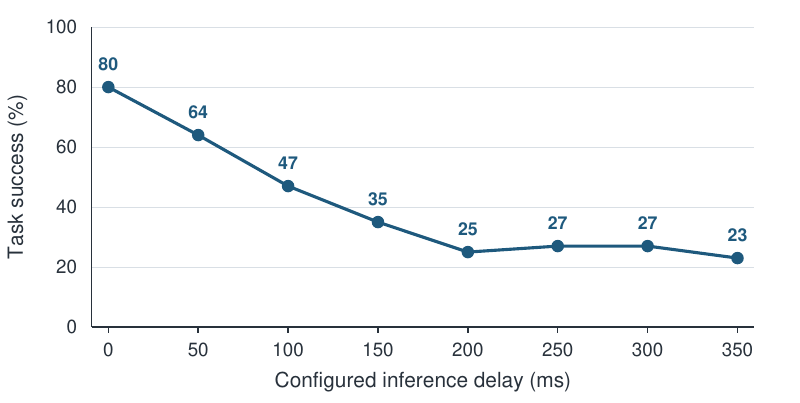}
  \caption{Task success on the moving-plate set-down task with synchronous $\pi_{0.5}$ execution. Each point summarizes 100 episodes at the indicated delay.}
  \label{fig:latency-task-success}
\end{figure}

Figure~\ref{fig:latency-task-success} shows that a delay of one control period (50\,ms) reduces success from 80\% to 64\%, a loss of 16 percentage points.
At two control periods (100\,ms), success is 47\%, and at 200\,ms it falls to 25\%, a loss of 55 points from baseline.
Beyond this initial decline, the four settings from 200 to 350\,ms yield 23--27\% success, with small fluctuations between settings.
A similar early decline appears in VLALagBench~\citep{wen2026vlalagbench}, where success for synchronous $\pi_{0.5}$ at the same target speed falls from 71.5\% at 0\,ms to 40.5\% at 100\,ms over 200 episodes per setting.

\begin{samepage}
At the nominal speed, the plate travels about 1\,cm in 100\,ms and 2\,cm in 200\,ms.
As a result, a placement computed from the earlier observation is less likely to align with the plate at execution time.
The delay sweep thus captures the combined effect of waiting and observation aging under synchronous execution.
For the action delivery policy in Section~\ref{sec:delivery}, these results motivate tracking when a response is used and how old its observation is at execution time.
The next study examines how concurrent demand and backend replication affect the response latency of the serving path.\par
\end{samepage}

\subsection{Concurrent Serving and Replica Scaling}
\label{sec:concurrent-serving}

\paragraph{Workload and Measurement.}
We evaluate the serving path with replay clients that send synthetic robot observations through one \pairouter gateway to a $\pi_{0.5}$ ARX X5 delta-pose policy.
Clients run on the server host and connect over loopback, using the standard SDK, authentication, observation adaptation, and backend routing.
Each request carries two raw $224\times224$ RGB images, structured robot state, and a fixed instruction, for a serialized payload of about 0.30\,MB.
These observations are generated in advance and replayed from memory, while the backend performs model inference for every request.
We deploy one or two identical model replicas using vLLM-Omni, each on an RTX 4090.
Both replicas use bfloat16, 10 inference steps, 10-action chunks, and \texttt{max\_num\_seqs=8}.

\begin{figure}[!htbp]
  \centering
  \includegraphics[width=\linewidth]{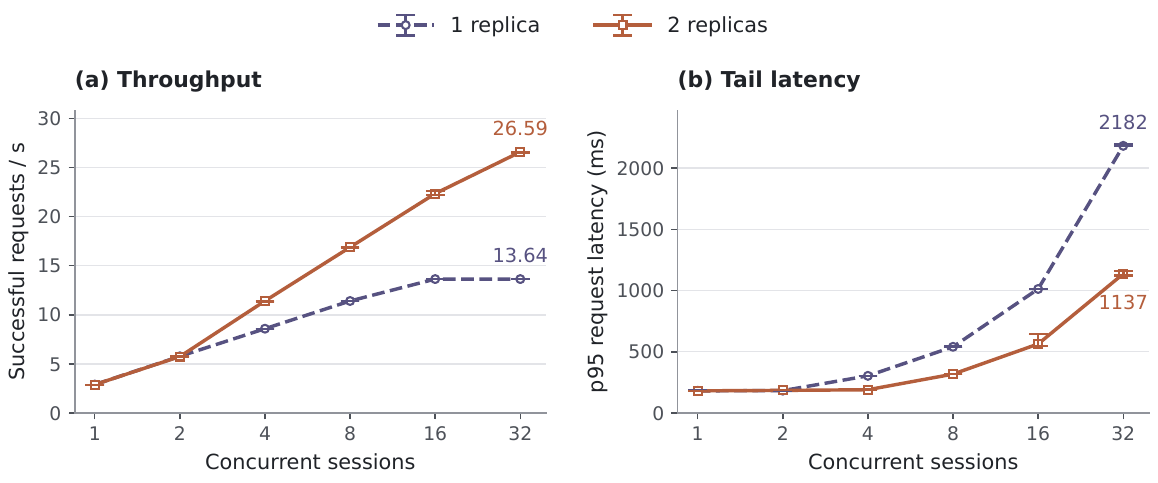}
  \caption{Concurrent serving of $\pi_{0.5}$ ARX through one gateway with synthetic observation replay.
  Points show the median of three runs; error bars span the minimum and maximum across runs.
  Each run uses a 180\,s measurement window after warmup, with one request in flight per session and a 166.7\,ms wait after each response.}
  \label{fig:concurrent-serving}
\end{figure}

To model synchronous action consumption, each session keeps one request in flight and waits $5/30$\,s after receiving its response, corresponding to five control steps at 30\,Hz.
With this consumption pattern, we vary the number of concurrent sessions $N\in\{1,2,4,8,16,32\}$ and replicas $R\in\{1,2\}$, with three repetitions per configuration.
Each run establishes new sessions, warms up for 30\,s, and then measures a shared 180\,s window; the order of the one- and two-replica blocks alternates between repetitions.
Throughput is the number of successful action responses whose completion timestamps fall within the measurement window, divided by 180\,s.
For latency, we use requests issued during the window and measure the full client-observed duration, including serialization, service processing, and response decoding.
Figure~\ref{fig:concurrent-serving} shows the median of each metric over the three repetitions, together with their minimum--maximum range.
Across 36 runs, 76,609 requests succeeded during measurement, with no request errors, reconnections, or connection failures.

\paragraph{Throughput and Response Latency.}
At one or two sessions, both deployments sustain about 2.9 requests per second per session, with p95 latency around 180\,ms.
As demand grows, single-replica throughput reaches a plateau at approximately 13.64\,req/s, remaining at this level as concurrency increases from 16 to 32 sessions while p95 rises from 1.01 to 2.18\,s.
Adding a second replica raises throughput progressively, with the gain increasing from 33\% at four sessions to 64\% at sixteen and 95\% at thirty-two.
At thirty-two sessions, two replicas deliver 26.59\,req/s and reduce p95 from 2182 to 1137\,ms, a 48\% decrease.
At this highest concurrency, the three repetitions yield 26.53--26.62\,req/s and 1124--1160\,ms p95, consistently combining nearly doubled throughput with substantially shorter response times.
The additional replica therefore turns increased compute capacity into more frequent action responses for the same client population.

The preceding comparison adds capacity for a fixed client population.
To examine whether that capacity can also serve proportionally more clients, we compare one replica serving $N$ sessions with two replicas serving $2N$ sessions.
Across the five pairs from $(N,R)=(1,1)$ versus $(2,2)$ through $(16,1)$ versus $(32,2)$, median throughput increases by $1.95$--$1.99\times$, with a 2--12\% increase in median p95 latency.
At the largest scale, sixteen sessions on one replica achieve 13.64\,req/s at 1013\,ms p95, whereas thirty-two sessions on two replicas achieve 26.59\,req/s at 1137\,ms p95.
Doubling both replicas and sessions thus preserves nearly the same per-session service rate while expanding aggregate throughput almost proportionally.
This provides a practical path for growing the number of robot sessions served through a shared gateway.

\subsection{Benchmark Evaluation and Real-Robot Demonstrations}
\label{sec:demonstrations}

Having examined action timing and serving capacity, we next consider task-level use of model services to address RQ3.
EBench compares task behavior under a common protocol, while the real-robot demonstrations show how configured service interfaces support different embodiments.
The final example follows a single task across providers, connecting planning, session changes, and outcome records over successive stages.

\subsubsection{EBench Tabletop Evaluation}
\label{sec:ebench}

We evaluate model services on the tabletop dexterous-and-precise manipulation tasks in EBench~\citep{gao2026ebench} under a common zero-shot protocol.
We test SageVLA-A2~\citep{ma2026sagevlaa2}, WALL-API-1.0~\citep{xsquare2026wallapi}, and Dream-1~\citep{dreamlabs2026dream1} accessed through Dream API.
All evaluated models, including those accessed through hosted APIs, are used directly without EBench-specific training or fine-tuning.
The two API services handle inference through their hosted endpoints.
We follow the official \texttt{test\_mini} protocol for the seven tabletop tasks, with 20 episodes per task and 140 episodes per evaluated service.
The tasks involve object collection, coordinated placement, insertion, and screw assembly on the simulated LIFT 2 robot with two R5a arms in Isaac Sim.
Physics advances at 60\,Hz, and the task-specific episode limits range from 1,500 to 3,500 simulation steps.
During each episode, the service receives the task instruction (rewritten for the zero-shot setting), camera observations, and robot state, and its returned actions drive the next steps of the interaction.

To capture both partial progress and task completion, we report the two official metrics, Score and success rate (SR), on a scale from 0 to 1.
Score averages the task-defined progress over episodes, while SR is the fraction of episodes that reach the final success conditions.
For each metric, the overall result is the unweighted mean across the seven tasks.
Table~\ref{tab:ebench-tabletop} presents the task-level results.

\begin{table}[!htbp]
  \centering
  \small
  \setlength{\tabcolsep}{5pt}
  \renewcommand{\arraystretch}{1.12}
  \begin{tabularx}{\linewidth}{@{}>{\raggedright\arraybackslash}p{0.37\linewidth}*{3}{>{\centering\arraybackslash}X}@{}}
    \toprule
    Task & SageVLA-A2~\citep{ma2026sagevlaa2} & WALL-API-1.0~\citep{xsquare2026wallapi} & Dream API \\
    & Score / SR & Score / SR & Score / SR \\
    \midrule
    Coffee-bean collection & 0 / 0 & 0.0143 / 0 & 0 / 0 \\
    Cup flipping and cookie collection & 0.0250 / 0 & 0.0300 / 0 & 0 / 0 \\
    Frame placement against a pen holder & 0.0667 / 0 & 0 / 0 & 0 / 0 \\
    Gear installation & 0 / 0 & 0 / 0 & 0 / 0 \\
    Peg insertion & 0 / 0 & 0 / 0 & 0.0500 / 0 \\
    Glasses packing & 0.0500 / 0 & 0 / 0 & 0 / 0 \\
    Nut tightening & 0 / 0 & 0.0500 / 0 & 0 / 0 \\
    \midrule
    Overall & 0.0202 / 0 & 0.0135 / 0 & 0.0071 / 0 \\
    \bottomrule
  \end{tabularx}
  \caption{Zero-shot EBench tabletop results under the official evaluation protocol, with 20 episodes per task.
  Each entry reports mean task progress (Score) and success rate (SR).}
  \label{tab:ebench-tabletop}
\end{table}

Under this zero-shot protocol, the overall Scores are 0.0202 for SageVLA-A2, 0.0135 for WALL-API-1.0, and 0.0071 for Dream API, with an overall SR of 0 for all three services.
The task-level results also show different patterns of partial progress, with SageVLA-A2 scoring highest on frame placement, WALL-API-1.0 on nut tightening, and Dream-1 on peg insertion.

The low completion rates highlight the challenge of transferring general policies to these tabletop scenarios, while the differing patterns of partial progress give each service a task-specific evaluation profile.
These profiles provide a starting point for investigating which stages of a task need a different service, a more explicit intermediate goal, or additional training data.
In \pairouter, task planning makes intermediate goals explicit, so subsequent evaluations can examine individual stages and compare candidate services under the same conditions.

Recorded outcomes then inform later service assignments and identify scenarios for collecting demonstrations or corrective trajectories.
By associating these records with instructions, embodiments, and served revisions, the platform connects application feedback to service evaluation and model adaptation, motivating Fine-tuning-as-a-Service (FaaS) as discussed in Section~\ref{sec:discussion}.
The following real-robot demonstrations complement this benchmark view with configured services executing concrete tasks, including a workflow composed across providers.

\subsubsection{Real-Robot Execution Across Model Services}
\label{sec:real-robot-services}

\begin{figure}[!htb]
  \centering
  \newcommand{\demopanel}[3]{%
    \begin{minipage}[t]{0.32\linewidth}
      \includegraphics[width=\linewidth]{figs/demonstrations/#1.jpg}\par\smallskip
      \small\raggedright\textbf{#2}\par #3
    \end{minipage}}
  \demopanel{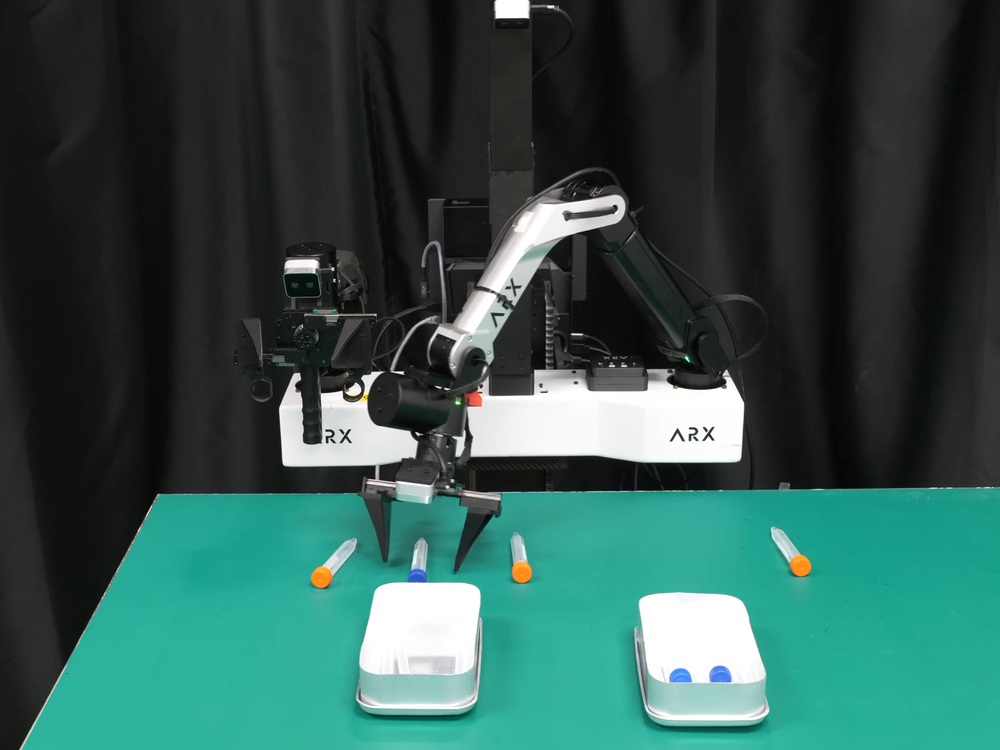}{(a) Test-tube sorting}{InternW0 / ARX LIFT 2}\hfill
  \demopanel{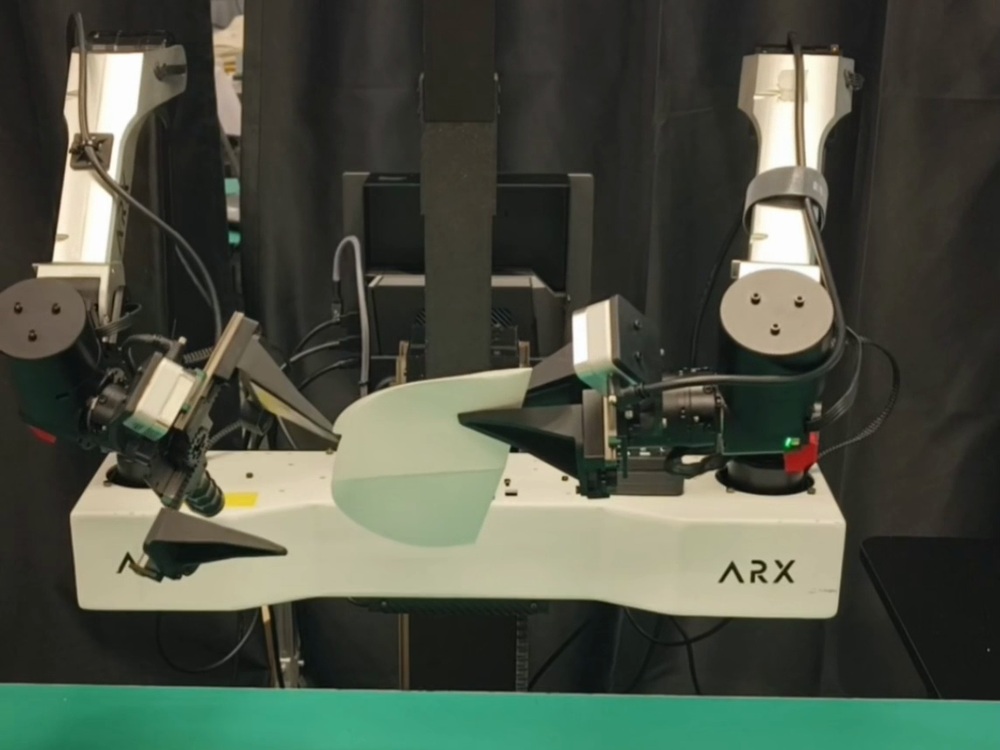}{(b) Filter-paper folding}{SageVLA-A2 / ARX LIFT 2}\hfill
  \demopanel{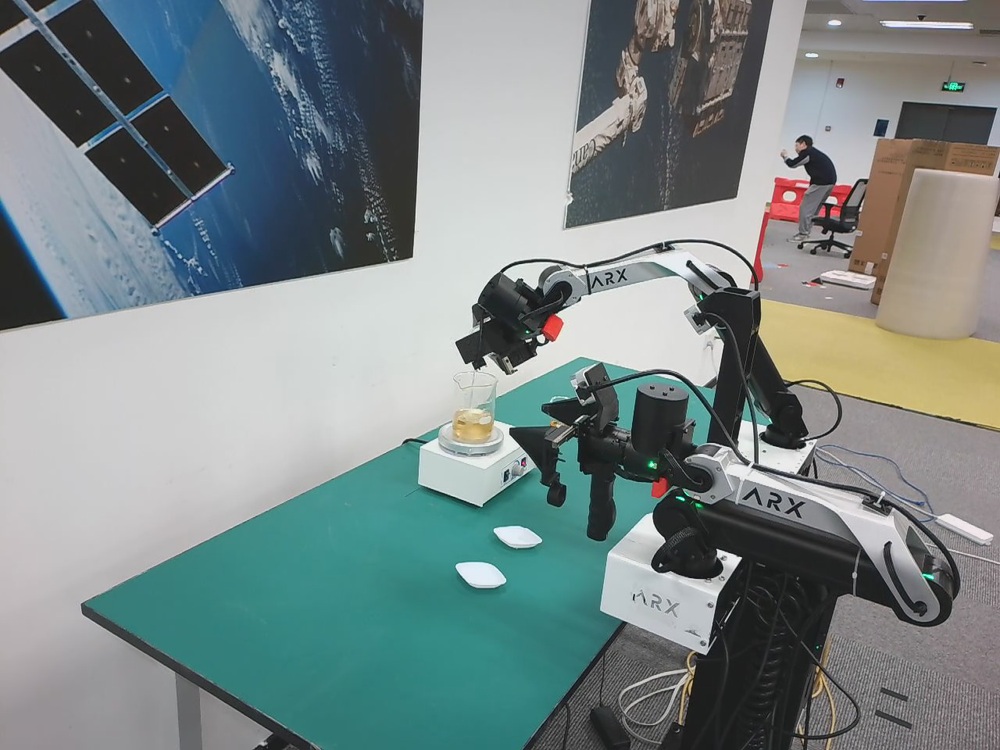}{(c) Luminol experiment}{InternW0-$\Delta$ / ARX LIFT 2}\par\medskip
  \demopanel{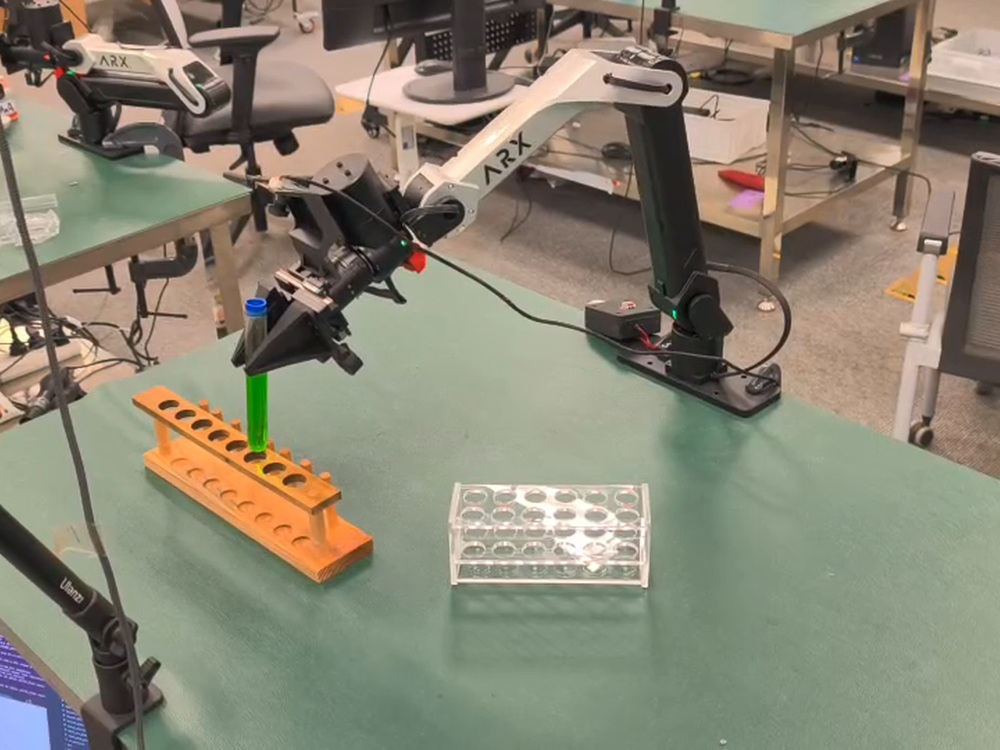}{(d) Tube transfer}{InternW0-$\Delta$ / ARX X5}\hfill
  \demopanel{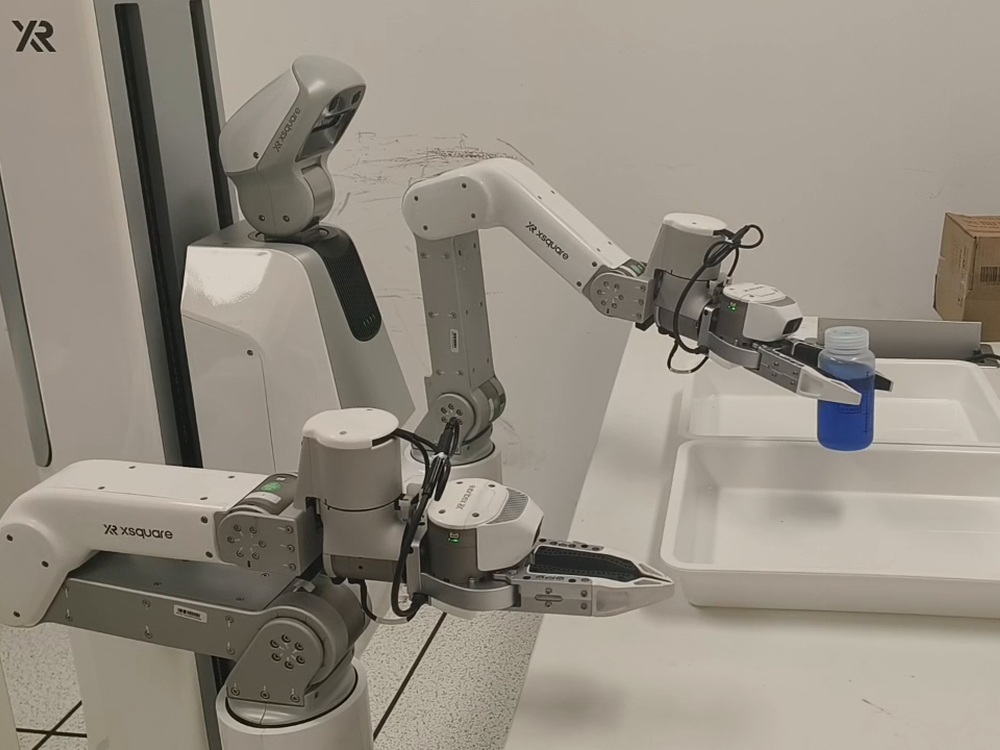}{(e) Reagent-bottle transfer}{Dream API / Quanta X1 Pro}\hfill
  \demopanel{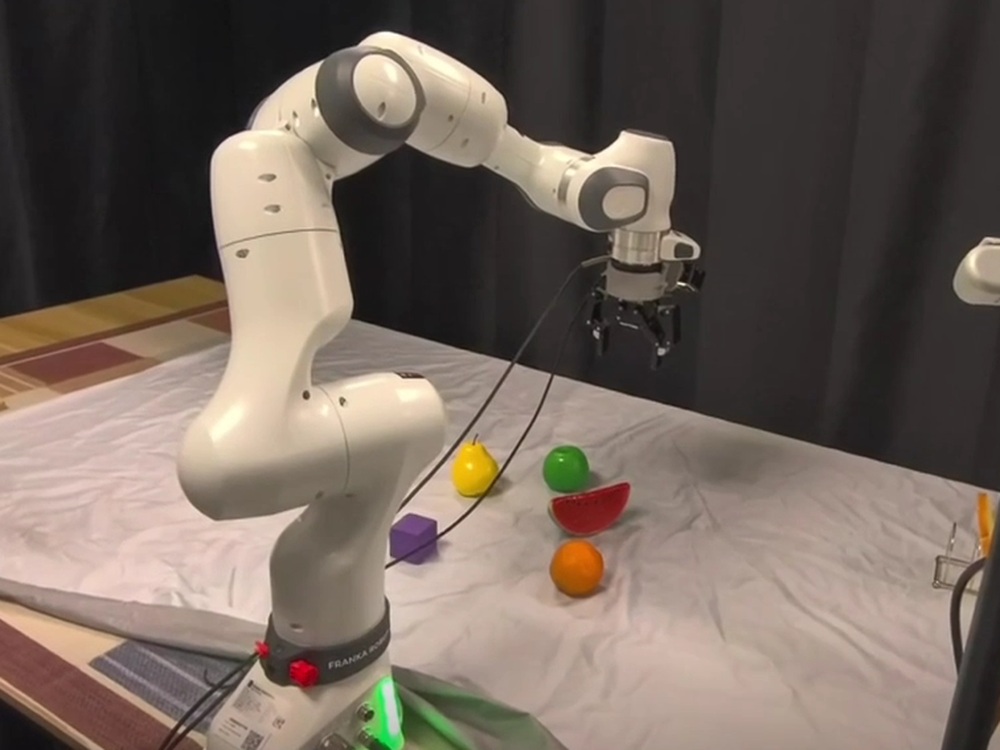}{(f) Object grasping}{Pokebot RoboAPI / Franka FR3}
  \caption{Representative frames from six separate real-robot runs.}
  \label{fig:real-robot-services}
\end{figure}

To examine this integration on physical hardware, we use recorded real-robot runs showing how the same serving platform connects different model services to robots and delivers actions for their assigned tasks.
The runs cover both lab-developed models and third-party services, with single-arm and dual-arm hardware.
Table~\ref{tab:real-robot-services} lists the demonstrated combinations, while Figure~\ref{fig:real-robot-services} shows representative frames of the task behavior observed in the recordings.

These deployments span several combinations of service interfaces and robot control conventions.
The ARX LIFT 2 runs lab-developed policies for bimanual manipulation, while the stand-alone ARX X5 uses the same serving path for a single-arm policy.
On the Quanta X1 Pro, separate Dream API and WALL-API-1.0 runs demonstrate how the robot can use different services through their configured observation and action mappings.
The Franka FR3 deployment extends this path to RoboAPI through its provider bridge.
Across these combinations, the platform identifies the selected service and embodiment, adapts the exchanged observations and actions, and associates the resulting execution with the serving configuration.
Building on these individual service deployments, the next example follows the handoff between services within one task.

\begin{table}[!t]
  \centering
  \small
  \setlength{\tabcolsep}{4pt}
  \renewcommand{\arraystretch}{1.15}
  \begin{tabularx}{\linewidth}{@{}>{\raggedright\arraybackslash}p{0.20\linewidth}>{\raggedright\arraybackslash}p{0.23\linewidth}>{\raggedright\arraybackslash}X@{}}
    \toprule
    Model or service & Robot & Recorded tasks \\
    \midrule
    InternW0~\citep{cai2026internw0} & ARX LIFT 2 & Part sorting, test-tube sorting, liquid pouring, and tube insertion \\
    SageVLA-A2~\citep{ma2026sagevlaa2} & ARX LIFT 2 & Test-tube sorting, funnel insertion, flask transfer, and filter-paper folding \\
    InternW0-$\Delta$~\citep{miao2026internw0delta} & ARX LIFT 2 & Luminol experiment \\
    InternW0-$\Delta$~\citep{miao2026internw0delta} & ARX X5 (single arm) & Test-tube transfer between racks \\
    Dream API~\citep{dreamlabs2026dream1} & Quanta X1 Pro & Reagent-bottle transfer between trays \\
    WALL-API-1.0~\citep{xsquare2026wallapi} & Quanta X1 Pro & Bottle transfer, tray placement on a scale, and solid-sample transfers \\
    Pokebot RoboAPI~\citep{poke2026roboapi} & Franka FR3 & Tabletop object grasping \\
    \bottomrule
  \end{tabularx}
  \caption{Recorded real-robot demonstrations through \pairouter.}
  \label{tab:real-robot-services}
\end{table}

\begin{figure}[!t]
  \centering
  \newcommand{\handoffpanel}[2]{%
    \begin{minipage}[t]{0.47\linewidth}
      \includegraphics[width=\linewidth]{figs/demonstrations/#1.jpg}\par\smallskip
      \small\raggedright #2
    \end{minipage}}
  \handoffpanel{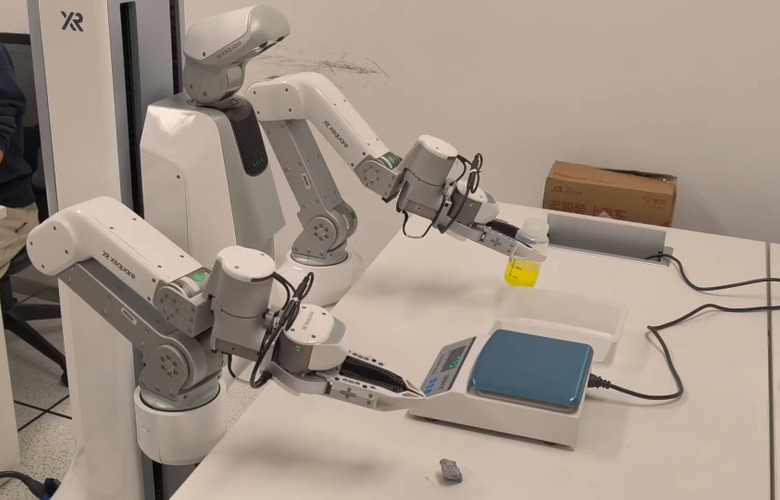}{\textbf{(a) Dream API.} Lift the bottle out of the tray.}\hfill
  \handoffpanel{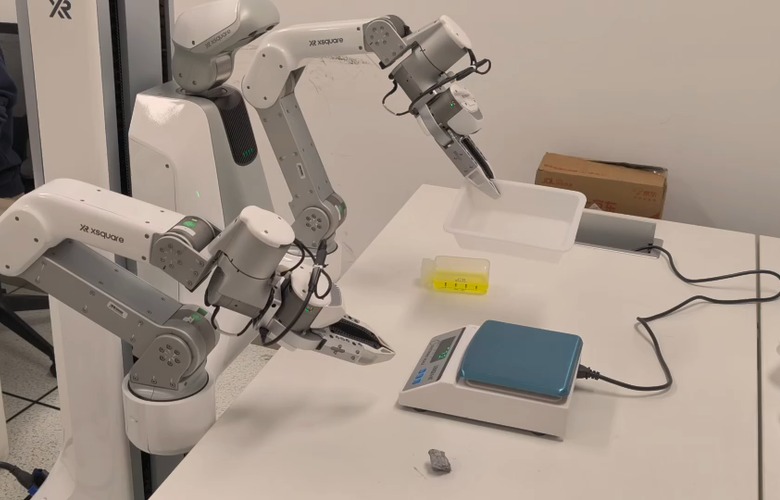}{\textbf{(b) WALL-API-1.0.} Move the empty tray to the scale.}\par\medskip
  \handoffpanel{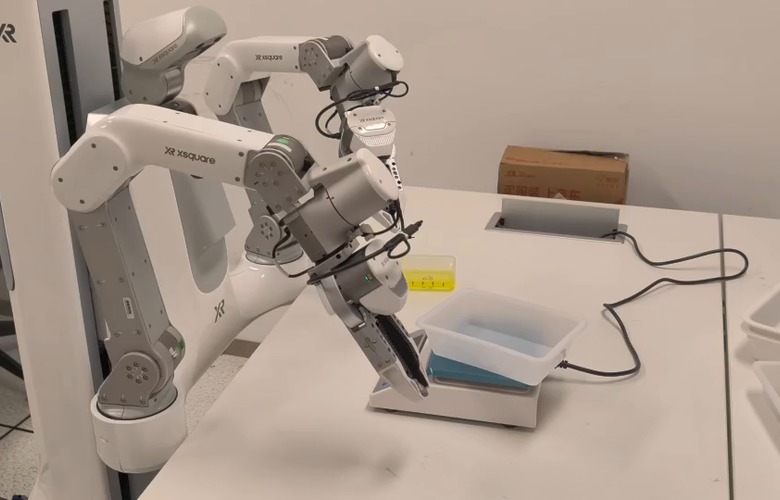}{\textbf{(c) WALL-API-1.0.} Transfer the metal sample.}\hfill
  \handoffpanel{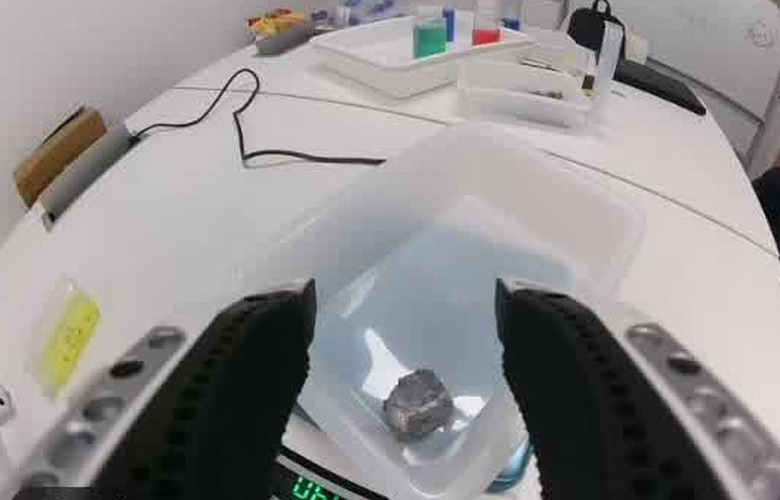}{\textbf{(d) Finish.} Sample released inside the tray.}
  \caption{Cross-provider execution on one Quanta X1 Pro. Panels (a)--(c) come from the external recording. Panel (d) is cropped from the live console camera feed and shows the final placement.}
  \label{fig:quanta-handoff}
\end{figure}

\subsubsection{Cross-Provider Task Execution on Quanta X1 Pro}
\label{sec:cross-provider-quanta}

We use a long-horizon laboratory manipulation task to examine how the platform coordinates successive stages assigned to different providers.
The tabletop initially contains a capped bottle of yellow liquid inside a translucent tray, an empty electronic scale, and a loose gray metal sample.
The goal is to place the sample in the tray on the scale, leaving the bottle on the tabletop.
To organize execution, Sage-S2.1-Flash~\citep{cai2026sages21flash} decomposes this goal into three ordered instructions.
For this run, we assign the first instruction to Dream API and the next two to X Square Robot's WALL-API-1.0.
All three are executed on the same Quanta X1 Pro, while the live console displays the active instruction and front and wrist camera views for the current session.

Figure~\ref{fig:quanta-handoff} follows the resulting sequence from clearing the tray to placing the sample.
The robot first uses Dream API to lift the capped bottle out of the tray and place it on the tabletop to the left.
With the tray cleared, it switches to WALL-API-1.0, grasps the tray by its rim, and sets it on the scale before releasing it.
This placement prepares the final stage, in which the robot continues with the same service to pick up the loose metal sample from the tabletop and release it into the tray.
The scene produced by each stage thus supplies the starting conditions for the next.

To coordinate these transitions, the client stops execution when the operator requests completion of the current subtask, and the workflow advances after the operator confirms the outcome.
At the transition from bottle removal to tray placement, the client opens a new session for WALL-API-1.0.
The final instruction uses another new session with the same service revision.
To preserve the task history across these session changes, the platform links each outcome and its execution timing to the task, subtask, episode, and served revision.
The final right-wrist view in Figure~\ref{fig:quanta-handoff}(d) shows the sample released inside the tray.
With all three subtasks confirmed by the operator, the task record marks the overall workflow as completed.

The completed sequence illustrates how \pairouter combines separate provider services within one robot application.
By making intermediate goals explicit, the task plan connects each service's contribution to the evolving physical scene.
At the same time, the configured adapters maintain a common robot interface, allowing the application to change providers through subtask assignments and session transitions while reusing its execution loop.
Because the execution records retain these assignments alongside confirmed outcomes, developers can trace what happened at each stage to the service and deployment that produced it.
These records also provide feedback for later service choices, so the same workflow supports both assembling applications from existing services and refining how those services are assigned.

\section{Conclusion and Discussion}
\label{sec:discussion}

We presented \pairouter, a provider-agnostic MaaS routing platform that connects heterogeneous model services to robot execution through shared contracts, backend routing, and action delivery.
This common path lets providers expose their capabilities and applications reuse integrations across services and robot embodiments.
The moving-target experiment shows why timely delivery matters, with task success falling from 80\% to 47\% when the configured inference delay increases from 0 to 100\,ms.
The concurrent serving study demonstrates near-linear replica scaling, with a second replica delivering $1.95\times$ throughput and reducing p95 latency by 48\% at thirty-two concurrent sessions.
The zero-shot EBench results highlight task generalization challenges and the value of connecting service evaluation to targeted adaptation.
Real-robot demonstrations further show how local models and third-party APIs support manipulation across embodiments, including consecutive execution by different providers within one task.
Together, these results establish a reusable basis for application development, service evaluation, and deployment at increasing concurrency, while the associated execution records support subsequent model and routing improvements.

\paragraph{Task Adaptation and FaaS.}
The EBench results motivate complementary forms of adaptation through service composition and model updates.
For tasks whose component skills are covered by available services, planning and routing could provide task-specific gains comparable to fine-tuning by matching each stage to a suitable policy.
A useful next step is to compare these approaches under matched task protocols, including their success, data requirements, and cost.
Pi API~\citep{physicalintelligence2026api} already couples provider-managed fine-tuning with hosted inference.
Across providers, FaaS could build on \pairouter's common interfaces and task records to coordinate this process across deployment scenarios.
Task, embodiment, and revision identifiers would link a difficult episode to its observation--action trajectory, which could be reviewed alongside additional demonstrations and operator corrections to assemble adaptation data.
Candidate revisions could then be compared on the same task protocol, deployed through the existing service interface, and used to update routing decisions.
This would let application feedback guide both which service to use and where further model adaptation is most valuable.

\paragraph{Pricing and Physical AI Token.}
The platform records calls, delivery timing, and task outcomes along one service path, providing complementary views of service use.
Future pricing can draw on these views to reflect both operating costs and delivered value.
Per-request or action-chunk fees are easy to meter, although chunk length and call frequency affect their comparability; charging for inference time instead follows computational use, while service duration measures continued availability.
Subscriptions offer predictable spending, and reserved capacity suits sustained demand with agreed concurrency or latency targets.
Task- or outcome-based fees connect payment to application value through agreed completion criteria and treatment of retries or human intervention.
A base fee plus metered usage can balance steady provision with demand fluctuations, including upstream LLM token charges~\citep{openrouter2026usage}.
From the perspective of actual action delivery and execution outcomes, a physical AI token could conceptually represent the physical capability delivered through a service.
By linking calls and resource costs to usable actions and task effects, it could help compare these pricing models and clarify what applications pay for.

\paragraph{6G and Edge Collaboration.}
The sensitivity to delayed actions in Section~\ref{sec:simulation} motivates treating network conditions as part of service placement and routing.
In this context, the low-latency and AI-related directions in IMT-2030~\citep{itu2023imt2030} suggest a closer relationship between communication and model serving.
Greater uplink capacity and more predictable delay could support richer observations and fresher action responses, while edge resources could host frequently used policies near robots and cloud resources support more demanding computation.
With this choice of deployment locations, routing could account for network conditions and backend load together, selecting a service according to when its actions are expected to reach the robot.
As robots move or demand changes, coordinated placement and routing could help maintain the timing needed for continuous interaction with the environment.

\paragraph{Composite API Services.}
The contract-based interface separates how a capability is invoked from how its backend produces a response.
This gives future API backends room to combine foundation models with simulation, planning, and code execution to provide increasingly complete capabilities.
For example, a model could propose a task plan, a simulator could evaluate candidate actions, and executable code could invoke specialized tools or implement the selected procedure.
Applications would access the resulting capability through a service contract, while providers could refine its internal components independently.
For routing, this makes the declared inputs, outputs, embodiment requirements, and response behavior central to comparing services.
A shared interface would thus allow improvements in models and software tools to reach robot applications through the same deployment path.

\paragraph{Safety, Data, and Responsibility.}
Failures in physical AI can damage equipment or injure people, so responsibility connects the decisions made throughout the service and execution path.
Model providers need to characterize service behavior and operating conditions, platform operators manage authorized access and traceable routing and delivery, and robot operators enforce local constraints through the robot's SDK and control stack.
Records linking observations, instructions, model revisions, returned actions, and execution outcomes can help reconstruct a failure and identify how these decisions interacted.
This shared evidence supports incident review and coordinated correction, while clear agreements establish who authorizes deployment and intervention.
Because observations and task histories can also reveal people, workplaces, and operational practices, their collection and reuse require explicit permissions, access controls, and retention policies.

\paragraph{Model Improvement, Routing, and RSI.}
The model memory in Section~\ref{sec:routing} already uses recorded outcomes to inform later service assignments, providing a starting point for closer coordination between routing and model development.
As models improve, routing can adapt to their changing capabilities, while routing outcomes can identify useful training data and further opportunities for model development.
Building on this feedback and the proposed FaaS cycle, a longer-term direction is recursive self-improvement (RSI), in which learning agents automatically propose, test, and retain updates to their own models or routing logic.
The improved system would then participate in producing and evaluating subsequent updates, making the improvement process itself part of the learning loop.
\pairouter can support this process with unified deployment, feedback, and validation interfaces, linking each revision to comparable execution records and evaluation outcomes across successive improvement cycles.

By connecting model access with physical execution, \pairouter supports the joint development of model services and robot applications.
Future work will connect deployment feedback to FaaS, compare service composition with fine-tuning, and use automated validation to develop routing that jointly accounts for network conditions, computation, and task performance.

\section*{Contributors}

Hanye Zhao\cofirst, Feng Jiang\cofirst, Yang Tang\cofirst, Zhe Cao, Zhengbang Zhu, Zicai Cui, Zihan Guo, Yukai Wang, Xinyu Li, Yuxiang Zhou, Jisong Cai, Zongbao Dai, Zhi Han, Baole Fang, Haoxiang Ma, Xing Gao, Yang Li, Ming Zhou\plead, Weinan Zhang\plead

\noindent\textbf{Platform Development}\\
Ming Zhou, Feng Jiang, Hanye Zhao, Yang Tang, Zhe Cao, Zhengbang Zhu, Zicai Cui, Zihan Guo, Zongbao Dai

\noindent\textbf{Experiments}\\
Hanye Zhao, Yang Tang, Yukai Wang, Xinyu Li, Yuxiang Zhou, Jisong Cai, Feng Jiang

\noindent\textbf{Application Support}\\
Zhi Han, Baole Fang, Haoxiang Ma, Xing Gao, Yang Li

\noindent\textbf{Project Leads}\\
Ming Zhou, Weinan Zhang

\noindent\textbf{Corresponding to}: zhouming@pjlab.org.cn, zhangweinan@pjlab.org.cn

\bibliographystyle{unsrtnat}
\bibliography{pai-pjlab}
\end{document}